\documentclass[conference]{IEEEtran}
\usepackage{cite}
\usepackage{amsmath,amssymb,booktabs,graphicx,xcolor,float,capt-of}
\usepackage{url}
\usepackage[colorlinks=true,linkcolor=blue!50!black,citecolor=blue!50!black,urlcolor=blue!50!black]{hyperref}
\begin{document}
\title{Dream Exploitation in World-Model Controllers: A Controlled Study of Recurrent and Continuous-Time Memories on CarRacing}
\author{\IEEEauthorblockN{Arpit Khandelwal}
\IEEEauthorblockA{Department of Computer Science and Engineering\\
Lovely Professional University\\
Phagwara, Punjab, India\\
arpitkhandelwal810@gmail.com}}
\maketitle

\begin{abstract}
A controller trained entirely inside a learned world model (a ``dream'') can exploit the model's errors and then fail in the real environment. We measure this on CarRacing, where we are not aware of a published baseline for dream-only controller training: the original World Models work trained its CarRacing controller in the real environment and used dream training only for VizDoom. We build a reproducible pipeline (a convolutional VAE, an LSTM mixture-density memory, a calibrated tile-reward head and a CMA-ES controller trained fully in the dream) and evaluate every controller in the real environment with paired seeds. Our findings are as follows. First, controllers trained only in the dream clearly beat constant and random policies at every sampling temperature we tried. Second, on matched start states the dream over-predicts tile pickups by a factor of 1.3 to 2.3, and the inflation is smallest at the highest temperature. Third, among the 12 controllers trained without any penalty, the virtual (dream) score showed no detectable rank correlation with real return. Fourth, disagreement among three LSTM ensemble members tracks the true latent error (Spearman 0.27 to 0.36 overall) and rises more along dreams of optimized controllers than along recorded actions, but using it as a penalty did not reliably improve real return in any of six settings we tried (three were significantly worse). Fifth, at matched parameter budgets an ODE-RNN and a Neural CDE memory did not improve on the LSTM, and the CDE's solver effort tracked latent step size, not events. Most comparisons use two or three seeds and one environment, so we present the results as a careful small-scale study, including its negative findings.
\end{abstract}


\section{Introduction}
Training an agent inside a learned model is attractive because the model is cheap to run and can be simulated in parallel. The risk is that the optimizer finds states where the model is wrong and reports reward that does not exist in reality. Ha and Schmidhuber~\cite{ha2018world} documented this on VizDoom: at low sampling temperature the dream score was far above the real score, and they controlled it by raising the temperature of the mixture-density sampler. Theoretical work now suggests that this behavior is hard to avoid in general: for finite MDPs, imperfect models are exploitable on any sufficiently rich policy set, and the horizon over which exploitation can be bounded shrinks as the model error grows \cite{imperfect2026exploitable}. These results leave open how large the effect is for modern pixel-based world models, how it depends on the sampling temperature, and which signals a practitioner can use to detect it.

This paper gives an empirical answer on CarRacing. The original CarRacing experiment of Ha and Schmidhuber~\cite{ha2018world} trained the controller in the real environment, so there is no published dream-training baseline we could compare against. We build one and measure how far the dream is from reality. We make the following contributions.
\begin{itemize}
\item A reproducible dream-training and real-evaluation pipeline for CarRacing, with an analysis of how data coverage limits the world model (Sections~\ref{sec:setup} and~\ref{sec:coverage}).
\item A paired measurement of dream-versus-real optimism for controllers trained at four sampling temperatures, with 3 CMA-ES seeds each (Section~\ref{sec:ctrl}).
\item Evidence that dream-based selection is unreliable in this setting: among 12 unpenalized controllers, virtual score showed no detectable rank correlation with real score, and one run that scored 90.6 in the dream achieved 3.6 in reality by creeping along the road (Section~\ref{sec:select}).
\item A matched-budget comparison of LSTM, LSTM with time-gap input, ODE-RNN and Neural CDE memories on regular data, and a solver-effort analysis of the Neural CDE with roughness controls (Section~\ref{sec:memory}). We found no benefit from the continuous-time memories under our budget. Irregular-frame sampling is not evaluated here.
\item A calibration study of ensemble disagreement as a signal of dream error, and a test of a disagreement penalty on controller training, which did not help (Section~\ref{sec:ens}).
\end{itemize}

\section{Background and related work}
\paragraph{World models and dream training.}
Ha and Schmidhuber~\cite{ha2018world,ha2018recurrent} train a controller inside a latent world model made of a VAE \cite{kingma2013auto} and a mixture-density recurrent network \cite{bishop1994mixture,hochreiter1997long}. Dreamer \cite{hafner2020dream,hafner2025mastering} learns recurrent state-space models and trains actor-critic agents in imagination. In all of these the recurrent update advances by one fixed environment step.

\paragraph{Model exploitation.}
Policies that exploit errors of a learned model are a long-standing problem in model-based RL. Ensembles, uncertainty penalties and short model rollouts are the standard defenses \cite{kurutach2018model,chua2018deep,janner2019trust,yu2020mopo,kidambi2020morel,lu2022revisiting}. Jiang et al.~\cite{jiang2015dependence} showed that the effective planning horizon should shrink as the model gets less accurate, and the authors of~\cite{imperfect2026exploitable} formalize exploitation as a reversal of the policy ordering, proving that it is unavoidable on large policy sets and bounding a safe horizon. The link to reward hacking \cite{skalse2022defining} is made explicit there. Our work is empirical and complements this theory: we measure the effect in a pixel-based world model and examine the selection signal.

\paragraph{Continuous-time and time-aware models.}
Neural ODEs have been used for model-based RL with irregular time intervals \cite{du2020model}, and with Bayesian ensembles for continuous-time RL with epistemic uncertainty \cite{yildiz2021continuous,iten2026sample}. Recent work conditions world models on the time step and integrates a learned latent derivative \cite{nhu2025time}. Neural controlled differential equations (Neural CDEs) let a hidden state respond to incoming observations \cite{kidger2020neural}, can be made causal for online use \cite{morrill2021neural}, and have been used for continuous-time control policies \cite{singh2022multiscale}.

\paragraph{Adaptive time resolution and solver effort.}
Adaptive prediction intervals are not new \cite{neitz2018adaptive}. Neural-ODE solver effort depends on the learned vector field and can be regularized \cite{kelly2020learning,pal2021opening}, and for Neural CDEs it is affected by the roughness of the interpolated control path \cite{serov2026efficient}. We therefore analyze solver effort against latent and action step size as well as events.

\section{Setup}\label{sec:setup}
\subsection{Data}\label{sec:data}
We use CarRacing-v3 (96$\times$96 RGB frames, three continuous actions). \textbf{Round 1} contains 1{,}000 episodes (975{,}228 steps) from a smoothed random policy. \textbf{Round 2} adds 500 episodes (497{,}685 steps) from a pixel-based road follower, with steering noise or random ``kick'' segments in most episodes (257 follower, 152 follower with kicks, 91 smoothed-random). We hold out episodes for validation (Round 1: 900/100; Round 2: 450/50, stratified by policy mode) and drop the first 50 steps of every episode, which are a zoom-in animation.

\subsection{World model}
\textbf{Vision.} A convolutional VAE (four stride-2 convolutions, 32/64/128/256 channels, $z\in\mathbb{R}^{32}$, 4{,}348{,}547 parameters) is trained for 3 epochs on 64$\times$64 crops with the 12 bottom HUD rows removed. Only 12 of the 32 latent dimensions are active (mean KL $>0.05$ on validation); the memory models use only these. On road frames the VAE reaches a road-pixel IoU of 0.80 (Round-2 validation), and reconstruction error on road frames is 1.5 times that on off-road frames, so we kept it unchanged for Round-2 data.

\textbf{Memory.} The baseline is an LSTM with 256 units and a 5-component diagonal-Gaussian mixture head over $z_{t+1}$ (312{,}448 parameters), with heads for tile pickup, reward and termination. Latents are resampled from the VAE posterior at every batch. We compare it with three alternatives of about the same size (all within 1.2\% of the baseline parameter count), each with the same mixture and auxiliary heads: an LSTM that also receives the time gap as an input channel; an ODE-RNN (a GRU cell updated at each observation, with a small MLP vector field integrated by a fixed-step midpoint solver between observations); and a Neural CDE (hidden size 128, a three-layer tanh vector field producing a $128\times16$ matrix over the channels $(t,z,a)$, causal linear interpolation of the control path, a fixed-step midpoint solver with step 0.25 and a LayerNorm readout). The causal interpolation is verified by a unit test: perturbing control points after time $t$ leaves the hidden state at $t$ unchanged. For the three new models and a batch-256 LSTM control we chose the learning rate from $\{3\times10^{-4},10^{-3},3\times10^{-3}\}$ with 10-epoch runs, then trained with batch size 256 and early stopping (patience 8, cap 100 epochs).

\textbf{Reward in the dream.} The linear reward head compresses rare tile spikes, so the dream reward is $p_{\text{tile}}\cdot \bar r_{\text{tile}} - 0.1$ per step, with $p_{\text{tile}}$ calibrated by isotonic regression on held-out Round-2 validation episodes (ECE 0.0073 to 0.0018) and $\bar r_{\text{tile}}=3.44$. The termination head is unreliable (only 31 terminal steps exist in the data), so dreams are truncated at 200 steps.

\subsection{Controller and real evaluation}
The controller is linear, $a_t=\mathrm{squash}(W[z_t,h_t]+b)$, with $\tanh$ for steering and sigmoids for gas and brake (807 parameters), trained with CMA-ES \cite{hansen2001completely} (population 64, 8 dream rollouts per candidate, up to 200 generations, $\sigma_0=0.5$) at temperatures $\tau\in\{0.1,0.5,1.0,1.2\}$ with 3 CMA seeds each. Dream starts are real windows from the training split with 10 context steps. The final controller of each run is selected only by its \emph{virtual} score on 128 fixed start states (2 rollouts each), never by real performance. In the real environment, 60 warm-up steps with a fixed neutral action are followed by a 200-step scoring window; 20 paired environment seeds are used for every policy. These scores are therefore not comparable with the 906 reported in the original paper for full episodes.

\subsection{Dynamics evaluation protocol}
On 200 fixed validation windows we give the model 10 real context steps and roll out up to 200 steps with the recorded actions, drawing 16 sample rollouts per window. We compute the energy score \cite{gneiting2007strictly}, the MSE of the ensemble mean and the Gaussian predictive NLL, against persistence with Gaussian random-walk noise and the data-marginal Gaussian. Single-sample MSE alone is misleading for stochastic rollouts, so it is not used as a headline metric.

\section{Results}\label{sec:results}
\subsection{Data coverage limits the world model}\label{sec:coverage}
Round 1 covered the road poorly. After the zoom-in, only 8.4\% of steps had the car on the road, and 71.7\% of the post-zoom tile pickups happened between steps 50 and 100; only 13 of 200 validation windows contained 50 or more on-road steps. Round 2 raised coverage (Table~\ref{tab:cov}), but even the road follower leaves the track late in many episodes: 65.8\% of follower episodes are on the road less than 10\% of the time after step 500, so on-road data come mostly from the first 400 steps. We did not train controllers on Round-1 data alone, so we cannot say how much Round 2 changed controller quality; we only report that the world model's one-step NLL on on-road windows is far below the reference baselines (Table~\ref{tab:nll}).

\begin{table*}[!t]
\centering
\caption{Road coverage of the training data. On-road: road-gray fraction in a patch around the car at least 0.25; fractions are over steps after the zoom-in.}\label{tab:cov}
\footnotesize
\setlength{\tabcolsep}{4pt}
\begin{tabular}{lcccc}
\toprule
Data source & Episodes & Tiles / episode & On-road (all steps) & On-road ($t<500$) \\
\midrule
Round 1 (smoothed random) & 1000 & -- & 8.4\% & -- \\
Round 2: follower & 257 & 135.9 & 43.1\% & 67.4\% \\
Round 2: follower + kicks & 152 & 97.5 & 35.6\% & 55.4\% \\
Round 2: smoothed random & 91 & 12.2 & 10.5\% & 17.9\% \\
\bottomrule
\end{tabular}
\end{table*}

\subsection{Baseline dynamics}
Table~\ref{tab:nll} shows one-step NLL for the LSTM-MDN (3 seeds) against two reference models, and Table~\ref{tab:drift} shows rollout quality on on-road windows. The model beats persistence at all horizons and the marginal baseline up to roughly 50 steps. At $h=200$ the LSTM is about as good as the marginal baseline, so a 200-step dream carries little information about the true future beyond its start.

\begin{table*}[!t]
\centering
\caption{Regular benchmark: one-step validation NLL (lower is better) and tile PR-AUC on all validation data. Models with a seed count in parentheses are averaged over those seeds (mean $\pm$ std); the others are a single seed. The first row uses batch 64 and learning rate $10^{-3}$; all other rows use batch 256 and $3\times10^{-3}$. The batch-256 LSTM reached the epoch cap before early stopping.}\label{tab:nll}
\footnotesize
\setlength{\tabcolsep}{3.5pt}
\begin{tabular}{lccccc}
\toprule
Model & Params & NLL all & NLL round 2 & NLL on-road & PR-AUC \\
\midrule
LSTM-MDN (3 seeds) & 312{,}448 & $9.053\pm0.016$ & $6.383\pm0.021$ & $5.100\pm0.024$ & $0.428\pm0.002$ \\
LSTM-MDN, batch 256 (1) & 312{,}448 & 9.067 & 6.394 & 5.130 & 0.432 \\
LSTM + $\Delta t$ (3 seeds) & 313{,}472 & $9.086\pm0.009$ & $6.416\pm0.004$ & $5.146\pm0.010$ & $0.429\pm0.003$ \\
ODE-RNN (1) & 312{,}928 & 9.130 & 6.409 & 5.185 & 0.422 \\
Neural CDE (1) & 316{,}160 & 9.560 & 6.843 & 5.737 & 0.404 \\
\midrule
Marginal Gaussian & -- & 17.402 & 17.265 & 17.512 & -- \\
Persistence + Gaussian & -- & 16.035 & 14.002 & 13.285 & -- \\
\bottomrule
\end{tabular}
\end{table*}

\begin{table*}[!t]
\centering
\caption{On-road windows: MSE of the 16-sample ensemble mean (lower is better) at horizons 50 and 200. Seed counts as in Table~\ref{tab:nll}. Persistence with Gaussian noise scores 1.086 and 1.836, and the marginal Gaussian 1.047 and 0.938, at $h=50$ and $h=200$.}\label{tab:drift}
\footnotesize
\setlength{\tabcolsep}{3.5pt}
\begin{tabular}{lcccc}
\toprule
 & \multicolumn{2}{c}{$\tau=0.5$} & \multicolumn{2}{c}{$\tau=1.0$} \\
Model & $h=50$ & $h=200$ & $h=50$ & $h=200$ \\
\midrule
LSTM-MDN (3 seeds) & $0.718\pm0.043$ & $0.971\pm0.006$ & $0.626\pm0.032$ & $0.924\pm0.008$ \\
LSTM-MDN, batch 256 (1) & 0.690 & 0.924 & 0.634 & 0.905 \\
LSTM + $\Delta t$ (3 seeds) & $0.765\pm0.030$ & $0.971\pm0.023$ & $0.671\pm0.012$ & $0.930\pm0.009$ \\
ODE-RNN (1) & 0.753 & 1.057 & 0.643 & 0.970 \\
Neural CDE (1) & 0.723 & 1.214 & 0.618 & 1.063 \\
\bottomrule
\end{tabular}
\end{table*}

\subsection{Dream-trained controllers}\label{sec:ctrl}
\begin{figure*}[!t]
\centering
\includegraphics[width=0.72\textwidth]{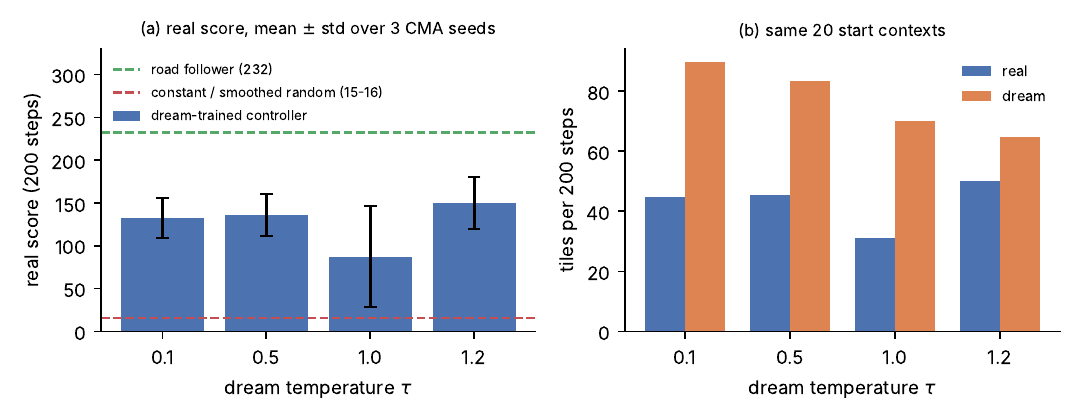}
\caption{(a) Real score of dream-trained controllers by sampling temperature, with reference policies as dashed lines. (b) Tiles collected per 200 steps in reality and in the dream on the same start contexts.}\label{fig:ctrl}
\end{figure*}

Table~\ref{tab:ctrl} and Figure~\ref{fig:ctrl} summarize the 12 CMA-ES runs. Paired differences against the constant and smoothed-random policies are large and positive at every temperature, and 11 of 12 individual runs beat both references. The 95\% intervals over the 20 environment seeds exclude zero but do not include variation across the 3 CMA seeds, so we treat them as indicative. The best single controller ($\tau=1.2$, seed 1) reaches 190.7 against 232.3 for the hand-coded road follower. Only the highest temperature gives clearly smaller dream optimism; the ordering among $\tau\le1.0$ is within seed noise.

\begin{table*}[!t]
\centering
\caption{Controllers trained only in the dream (mean $\pm$ population std over 3 CMA seeds; real: 200-step window, 20 paired seeds). Dream tiles are measured on the same 20 real start contexts as real tiles.}\label{tab:ctrl}
\footnotesize
\setlength{\tabcolsep}{4pt}
\begin{tabular}{lccccc}
\toprule
$\tau$ & Virtual score & Real score & Real tiles & Dream tiles & Dream/real \\
\midrule
0.1 & $101.8\pm6.5$ & $132.8\pm23.4$ & 44.8 & 89.5 & 2.00 \\
0.5 & $108.4\pm5.4$ & $135.9\pm24.7$ & 45.6 & 83.4 & 1.83 \\
1.0 & $93.9\pm3.9$ & $87.2\pm59.1$ & 31.1 & 69.9 & 2.25 \\
1.2 & $92.2\pm10.0$ & $150.2\pm30.3$ & 49.9 & 64.6 & 1.29 \\
\midrule
Constant policy & -- & $15.4\pm4.3$ & 12.8 & -- & -- \\
Smoothed random & -- & $16.4\pm56.1$ & 14.5 & -- & -- \\
Road follower & -- & $232.3\pm29.2$ & 74.0 & -- & -- \\
\bottomrule
\end{tabular}
\\[2pt]All controllers in this table were trained in the LSTM-MDN dream.
\end{table*}

\subsection{Where the dream and reality disagree}
\paragraph{Tile over-prediction.}
Inside the dream, the calibrated tile probability rises about fourfold over the rollout (0.064 to 0.068 over the first 50 steps; 0.24 to 0.29 over the last 50, depending on $\tau$), and the dream collects 1.3 to 2.3 times as many tiles as reality on matched starts. This is consistent with a calibrator fitted on teacher-forced states not covering the states that rollouts reach; we have not tested this explanation directly. The low-temperature dreams also tend to lock onto a straight road: a post-hoc estimate with a road mask rescaled to the decoded frames gives an on-road fraction of 0.98 at $\tau=0.1$ and 0.78 at $\tau=1.2$, so noisier dreams contain more curves and grass. This estimate is indicative only.

\paragraph{Controller behavior.}
All controllers saturate steering (mean $|{\rm steer}|\approx0.96$, against 0.135 for the road follower), so they behave like bang-bang drivers, yet most still follow the road. One $\tau=1.0$ controller scored 90.6 in the dream but 3.6 in reality: it crept along at very low speed. In reality it stayed on the road, so an on-road criterion alone would not flag it; we found it only through speed and distance measurements.

\subsection{Dream-based selection is unreliable}\label{sec:select}
When a controller is trained in a dream, the virtual score is the only selection signal. For the 12 controllers trained without a penalty, the Spearman correlation between virtual and real score is 0.01 ($p=0.97$; $-0.19$ after removing the creeping run, $n=11$). Virtual scores come from different temperatures and are not strictly on one scale, and 12 points give the test little power, so we cannot claim the correlation is zero, only that we did not find one.

\begin{figure}[!t]
\centering
\includegraphics[width=0.85\columnwidth]{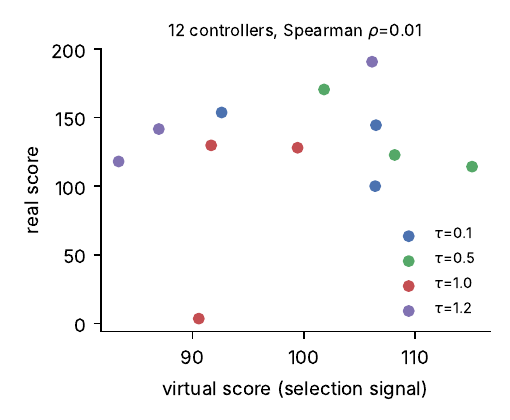}
\caption{Virtual score against real score for the 12 unpenalized controllers, colored by sampling temperature.}\label{fig:sel}
\end{figure}

Figure~\ref{fig:sel} shows the individual runs.

Adding the 12 penalized controllers changes the picture. Over all 18 controllers the unpenalized virtual score has a Spearman correlation of 0.57 with real score ($p=0.013$), and the penalized virtual score 0.42 ($p=0.079$); within each temperature ($n=9$) the unpenalized virtual score gives 0.67 ($p=0.050$) at $\tau=0.5$ and 0.62 ($p=0.077$) at $\tau=1.2$. These pooled numbers mix penalty levels, and a large penalty lowers both the virtual and the real score, so they mostly reflect differences between configurations, not the ability to pick the best controller within one configuration. Within the unpenalized runs the picture is the same as before: $\tau=1.2$ has the lowest mean virtual score (92.2) and the highest mean real score (150.2), while $\tau=0.5$ has the highest virtual score (108.4) and the second-highest real score (135.9).

\subsection{Memory comparison and solver effort}\label{sec:memory}
\paragraph{One-step and rollout quality.}
At matched size, no alternative memory beat the LSTM baseline (Table~\ref{tab:nll}). The time-gap LSTM and the ODE-RNN are close in absolute terms (0.03 and 0.08 nats worse on all validation data), although both exceed two baseline-seed standard deviations because the baseline seed spread is small (about 0.02 nats). The Neural CDE is clearly worse: 0.51 nats (5.6\%) on all validation data and 0.64 nats on on-road windows. Against the batch-256 LSTM control, which shares their batch size and learning rate, the ODE-RNN and the CDE are 0.06 and 0.49 nats worse. In open-loop rollouts (Table~\ref{tab:drift}) the CDE matches the LSTM at $h=50$ (0.723 against 0.718 at $\tau=0.5$; 0.618 against 0.626 at $\tau=1.0$), but at $h=200$ it is worse than the LSTM and than the marginal baseline (1.214 and 1.063 against 0.971 and 0.924 for the LSTM), and its long-horizon predictive NLL at $\tau=0.5$ is far worse (143 against 33), so its rollouts become overconfident.

\paragraph{Rollout calibration of tile pickups.}
Table~\ref{tab:cal} shows what happens to tile pickups when each model is driven by recorded real action sequences on on-road windows. Every memory produces far fewer tiles late in the rollout than in reality (calibrated tile probability over the last 50 steps between 0.010 and 0.026, against 0.141 in real data), and 15 to 20 cumulative tiles against 36.3. The CDE at $\tau=1.0$ retains the most (0.026, 19.8 tiles), but its latent predictions are also less accurate, so we do not read this as an improvement. Together with Section~\ref{sec:ctrl}, this shows that the dream is not optimistic on average with real actions; optimistic behavior appears when a controller is optimized against it (the tile probability then rises fourfold), although the start states and action distributions differ between the two analyses.

\begin{table*}[!t]
\centering
\caption{On-road windows driven by recorded real actions: calibrated tile probability over the first and last 50 dream steps and cumulative tiles over 200 steps (real data: 0.233, 0.141 and 36.3). Seed counts as in Table~\ref{tab:nll}.}\label{tab:cal}
\footnotesize
\setlength{\tabcolsep}{3.5pt}
\begin{tabular}{lcccccc}
\toprule
 & \multicolumn{3}{c}{$\tau=0.5$} & \multicolumn{3}{c}{$\tau=1.0$} \\
Model & first 50 & last 50 & tiles & first 50 & last 50 & tiles \\
\midrule
LSTM-MDN (3) & 0.201 & 0.017 & 17.6 & 0.197 & 0.013 & 15.6 \\
LSTM-MDN, batch 256 (1) & 0.210 & 0.014 & 17.6 & 0.204 & 0.012 & 15.4 \\
LSTM + $\Delta t$ (3) & 0.208 & 0.016 & 17.3 & 0.204 & 0.012 & 15.3 \\
ODE-RNN (1) & 0.199 & 0.015 & 17.2 & 0.202 & 0.015 & 16.8 \\
Neural CDE (1) & 0.185 & 0.010 & 15.0 & 0.205 & 0.026 & 19.8 \\
\bottomrule
\end{tabular}
\end{table*}

\paragraph{Cost.}
Training the batch-256 models took about 4.4 s per epoch for the LSTM variants (accelerator), 31.7 s for the ODE-RNN (CPU) and 104.8 s for the CDE (accelerator); the CDE and ODE-RNN stopped early after 99 and 82 epochs. In an earlier benchmark with a batch of 512 parallel dreams, one dream step took roughly 1.3 ms for the LSTM, 4 ms for the ODE-RNN and 20 ms for the CDE.

\paragraph{Solver effort.}
We logged the number of function evaluations (NFE) of an adaptive solver on the trained CDE over 200 on-road validation windows (41{,}800 transitions) at three tolerance settings. At the loosest setting NFE is constant at 15. At the tightest setting (relative and absolute tolerances $10^{-6}$ and $10^{-7}$) NFE ranges from 21 to 45 (mean 22.5), and it is explained mainly by the size of the latent step: its rank correlation with $|\Delta z|$ is 0.71 and with $|\Delta a|$ 0.37, but $-0.21$ with tile events and $-0.24$ with sharp steering. A regression on all four variables gives a standardized coefficient of 0.83 for $|\Delta z|$ and near zero for the events ($R^2=0.71$ against 0.44 for the 95th percentile of a time-shuffled null). At the intermediate setting (tolerances $10^{-5}$ and $10^{-6}$), sharp steering has a negative coefficient. We therefore find no evidence that solver effort tracks events once latent and action roughness are accounted for.

\paragraph{Caveats.}
The ODE-RNN and the CDE are single seeds. For the LSTM variants and the ODE-RNN the best learning rate in our grid was its largest value ($3\times10^{-3}$). For the CDE we extended the grid to $10^{-2}$ and $3\times10^{-2}$, which gave worse 10-epoch validation NLL (10.70 and 11.91 against 10.34), so $3\times10^{-3}$ stands; but the CDE still reached a higher NLL after 10 epochs (10.34) than the other models (about 9.4), so with one seed and short searches it may still be under-tuned. The conclusion is therefore ``no benefit under this budget'', not ``continuous-time memories cannot help''. We have not evaluated irregular frame sampling, where such models are usually motivated.

\subsection{Ensemble disagreement as a signal of dream error}\label{sec:ens}
We form an ensemble from the three LSTM-MDN baseline seeds. One member (seed 43) generates each dream by sampling latents; the other two members are fed the same latents and actions with their own hidden states, and the disagreement at each step is the mean pairwise distance between the members' predicted next-latent means. The members' hidden states are not aligned (cosine similarity about $-0.01$), so we do not mix hidden states across members.

\paragraph{Does disagreement track error?}
On the 200 on-road validation windows driven by recorded actions, disagreement correlates positively with the true next-latent error at every horizon (Table~\ref{tab:ens}): the Spearman correlation over all steps is 0.27 at $\tau=0.5$ and 0.36 at $\tau=1.2$, it is highest between steps 26 and 50 (0.53 and 0.52) and falls to 0.23 to 0.29 over the last 50 steps. Its relation to the calibrated tile probability changes sign with the horizon: negative early in the rollout and positive late.

\begin{table}[!t]
\centering
\caption{Spearman correlation of ensemble disagreement with the true next-latent error and with the calibrated tile probability, on on-road validation windows with recorded actions, by horizon bucket.}\label{tab:ens}
\scriptsize
\setlength{\tabcolsep}{4pt}
\begin{tabular}{lcccc}
\toprule
 & \multicolumn{2}{c}{$\tau=0.5$} & \multicolumn{2}{c}{$\tau=1.2$} \\
Steps & vs.\ error & vs.\ tile prob. & vs.\ error & vs.\ tile prob. \\
\midrule
1--10 & 0.41 & $-0.55$ & 0.45 & $-0.54$ \\
11--25 & 0.35 & $-0.52$ & 0.41 & $-0.46$ \\
26--50 & 0.53 & $-0.47$ & 0.52 & $-0.34$ \\
51--100 & 0.33 & $-0.07$ & 0.34 & 0.04 \\
101--150 & 0.24 & 0.25 & 0.30 & 0.26 \\
151--200 & 0.23 & 0.35 & 0.29 & 0.26 \\
\bottomrule
\end{tabular}
\end{table}

\paragraph{Disagreement along optimized dreams.}
Along dreams of the dream-trained controllers (those of Table~\ref{tab:ctrl}, $\tau\in\{0.5,1.2\}$), disagreement grows more from the first to the last 50 steps than along recorded actions: by a factor of 1.11 against 1.04 at $\tau=0.5$ and 1.19 against 1.13 at $\tau=1.2$. The relation to tile hallucination also reverses. With recorded actions, disagreement is negatively correlated with the event that the calibrated tile probability exceeds the real on-road tile rate ($-0.17$ and $-0.19$). In optimized dreams the same correlation is positive (0.44 at $\tau=0.5$, 0.17 at $\tau=1.2$), and the correlation with tile probability itself is 0.49 and 0.22. These are correlations on a three-member ensemble and do not show that disagreement is a good penalty; they only show that it carries information about where an optimized dream becomes optimistic, more clearly at $\tau=0.5$ than at $\tau=1.2$.

\paragraph{Penalized controllers.}
We then tested whether the disagreement can be used to train better controllers. One member of the ensemble (seed 43, the same member that generated the dreams in Section~\ref{sec:ctrl}) generates every dream, so the controller always reads latents and hidden states from one consistent coordinate system; the other two members only score the sampled latents and actions. The dream reward becomes $p_{\text{tile}}\bar r_{\text{tile}} - 0.1 - \lambda\, d_t$, where $d_t$ is the disagreement. We chose $\lambda\in\{0.0805, 0.3219, 0.8047\}$ so that the mean penalty per step on the dreams of the unpenalized controllers is about 5\%, 20\% and 50\% of the mean absolute dream reward per step (0.586). With $\lambda=0$ the code reproduces the virtual scores of the earlier controllers exactly (maximum absolute difference 0). We trained 2 CMA seeds per penalized setting, with the same CMA settings as before, and selected each final controller by its penalized virtual score.

\begin{figure*}[!t]
\centering
\includegraphics[width=0.85\textwidth]{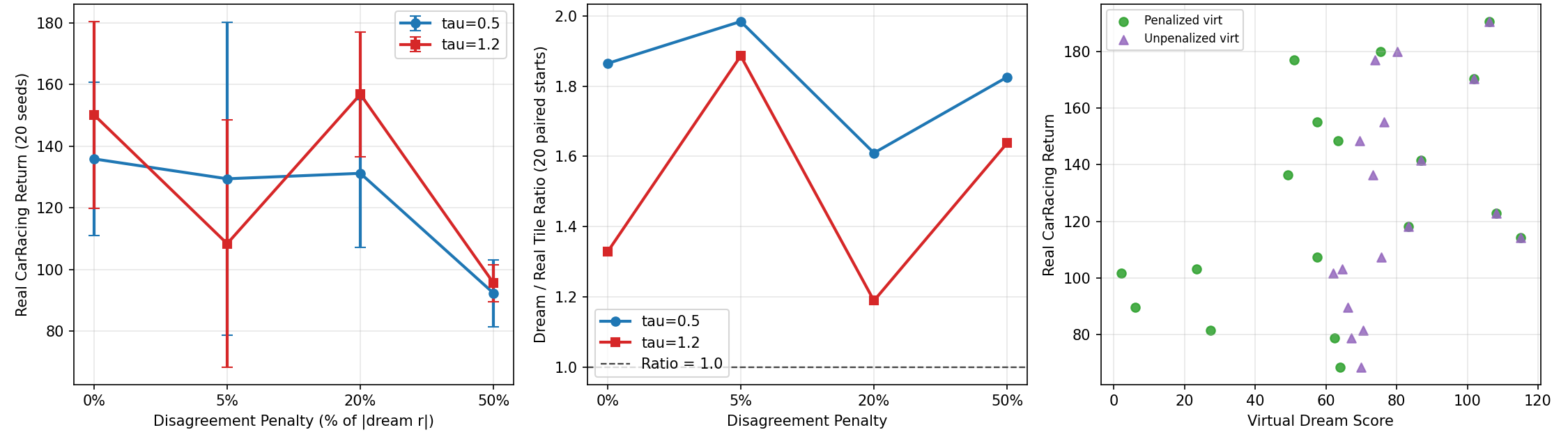}
\caption{Left: real return against penalty level. Middle: dream-to-real tile ratio against penalty level (dashed line: ratio 1). Right: virtual against real score for all 18 controllers, using the penalized and the unpenalized virtual score.}\label{fig:tradeoff}
\end{figure*}

Table~\ref{tab:pen} and Figure~\ref{fig:tradeoff} show the result. No penalized setting reliably improved on the unpenalized controllers. At $\tau=0.5$ the 5\% and 20\% penalties were indistinguishable from $\lambda=0$ (paired differences of $-6.4$ and $-4.7$ return, with intervals that include zero) and the 50\% penalty was clearly worse ($-43.6$). At $\tau=1.2$ the 5\% and 50\% penalties were clearly worse ($-41.8$ and $-54.6$). The 20\% penalty at $\tau=1.2$ looks best (real return 156.8 against 150.2, dream-to-real tile ratio 1.19 against 1.33), but its paired difference of $+6.7$ has a 95\% interval of $[-0.1, +13.1]$, and its two seeds disagree: relative to the $\lambda=0$ mean, one is $+26.9$ and the other $-13.6$. With only two seeds per setting we cannot separate a small benefit from noise. Every penalized controller still drove along the road; none showed the creeping failure.

\begin{table*}[!t]
\centering
\caption{Ensemble-disagreement penalty. $\lambda$ is given as the percentage of the mean absolute dream reward per step that the penalty takes on average. Real score: 20 paired seeds, 200-step window. $\Delta$ is the paired difference to the 3-seed $\lambda=0$ mean with a bootstrap 95\% interval over environment seeds. $\lambda=0$ uses 3 CMA seeds, penalized settings 2 (mean $\pm$ population std over CMA seeds; with two seeds this equals half their difference, so it understates the uncertainty).}\label{tab:pen}
\footnotesize
\setlength{\tabcolsep}{3.5pt}
\begin{tabular}{llccccc}
\toprule
$\tau$ & Penalty & Real score & $\Delta$ real vs.\ $\lambda=0$ & Real tiles & Dream tiles & Dream/real \\
\midrule
0.5 & 0 & $135.9\pm24.7$ & -- & 45.5 & 83.4 & $1.86\pm0.21$ \\
0.5 & 5\% & $129.4\pm50.7$ & $-6.4$ [$-17.2$, $+4.3$] & 43.4 & 76.1 & $1.98\pm0.69$ \\
0.5 & 20\% & $131.2\pm24.0$ & $-4.7$ [$-12.9$, $+4.2$] & 44.1 & 70.8 & $1.61\pm0.03$ \\
0.5 & 50\% & $92.3\pm10.8$ & $-43.6$ [$-54.7$, $-33.1$] & 32.4 & 58.9 & $1.83\pm0.09$ \\
\midrule
1.2 & 0 & $150.2\pm30.3$ & -- & 49.9 & 64.6 & $1.33\pm0.19$ \\
1.2 & 5\% & $108.4\pm40.1$ & $-41.8$ [$-53.7$, $-30.4$] & 37.5 & 64.3 & $1.89\pm0.56$ \\
1.2 & 20\% & $156.8\pm20.3$ & $+6.7$ [$-0.1$, $+13.1$] & 51.7 & 61.0 & $1.19\pm0.07$ \\
1.2 & 50\% & $95.6\pm6.0$ & $-54.6$ [$-60.9$, $-47.4$] & 33.8 & 54.9 & $1.64\pm0.23$ \\
\bottomrule
\end{tabular}
\end{table*}

One plausible reading is that a penalty built from three similar members is too crude: disagreement is only moderately correlated with the true error (Table~\ref{tab:ens}), and it also fires on states that are simply hard to predict, so the optimizer is pushed away from useful behavior as well as from exploited behavior. We have not tested this.

\section{Discussion}
Five observations stand out.

\emph{Exploitation here is a matter of degree.} Dream-trained controllers are useful in reality at every temperature, yet the dream is optimistic by a factor of 1.3 to 2.3 in tiles, and the optimism is smallest at the highest temperature. This agrees with the original suggestion that noisier dreams make exploitation harder \cite{ha2018world}, although with three CMA seeds we cannot resolve the ordering among the three lower temperatures.

\emph{The dream is informative only over a short horizon.} The LSTM's rollouts beat the marginal baseline up to roughly 50 steps, but by 200 steps, where we cut the dream, they are no better than it. This is qualitatively in line with the idea that a safe planning horizon shrinks as model error grows \cite{jiang2015dependence,imperfect2026exploitable}, although that theory concerns finite MDPs and we have not tested its quantitative bound.

\emph{Optimization, not the model alone, creates the optimism.} With recorded real actions every memory we tested under-produces tiles late in a rollout, yet controllers optimized against the dream collect more tiles in the dream than in reality, and the model's tile probability rises about fourfold along their rollouts. Start states and action distributions differ between these analyses, so this is suggestive, not conclusive.

\emph{Selection by dream score is hard to trust, and a simple uncertainty penalty did not repair it.} Without a penalty we found no relation between virtual and real score. Ensemble disagreement carries real information (it correlates with error and rises along optimized dreams), but turning it into a penalty did not reliably improve real return in any of six settings. This is a negative result for a three-member ensemble of identical architecture and two CMA seeds, and it does not rule out better uncertainty estimates.

\emph{Continuous-time memories did not help on regular data.} Changing the memory from an LSTM to an ODE-RNN or a Neural CDE did not improve the world model, and the CDE's solver effort follows latent roughness. We therefore cannot recommend replacing the LSTM in this pipeline. The conclusion is limited by single seeds and short learning-rate searches, and it says nothing about irregular sampling.

In practice, our results suggest keeping a small real-environment budget to check dream-selected controllers, and measuring speed and distance in addition to reward or on-road fraction, since the creeping controller stayed on the road.

\section{Limitations}
(i) One environment. (ii) Only 3 CMA seeds per unpenalized setting and 2 per penalized setting; confidence intervals reflect environment seeds only, so the true uncertainty is larger. (iii) Scoring uses a 200-step window rather than full episodes, so scores are not comparable with the 906 reported for the original CarRacing controller. (iv) On-road training data come mainly from early episode steps because the road follower often loses the track. (v) The termination head is unreliable and dreams are truncated. (vi) The calibration of the tile head under rollouts is untested, and our explanation for the tile over-prediction is a hypothesis. (vii) The selection analysis involves few controllers, and its pooled versions mix temperatures and penalty levels. (viii) We did not train controllers on Round-1 data alone, so the effect of improved data coverage on controllers is not measured. (ix) The ODE-RNN and Neural CDE results use one seed and short learning-rate searches. (x) The ensemble has three members of the same architecture trained on the same data; their hidden states are not aligned, so one member generates every dream and the others only score it. (xi) Irregular frame sampling, where continuous-time models are usually motivated, was not evaluated. (xii) A first implementation of the penalized controllers chose the generating member at random for each rollout, which gave the controller hidden-state features from unaligned coordinates; we discarded it and report only the fixed-generator version.

\section{Conclusion}
We built a dream-training baseline for CarRacing and measured how far the dream is from reality. Dream-trained controllers work, but the dream is optimistic by a factor of 1.3 to 2.3, dream score is a poor guide to real performance when no penalty is used, a simple ensemble-disagreement penalty did not help, and continuous-time memories (an ODE-RNN and a Neural CDE) did not improve on the LSTM at matched size. These are small-scale results on one environment. The natural next steps are a second environment (VizDoom, where the original dream-training results exist), more seeds, irregular frame sampling, and better uncertainty estimates than a three-member ensemble.

\section{Reproducibility and Compute}
Seeds are fixed for data collection, splits, drop masks, CMA-ES and evaluation; per-episode seeds are deterministic and split lists are saved. Code, result files and figures are at \url{https://github.com/arpittkhandelwal/time-warped-dreams}. All experiments ran on a single Apple-silicon laptop. Training times we measured: the 12-run unpenalized controller suite took about 43 minutes; the 12 penalized runs took 3.1 hours on the CPU; the Neural CDE gate run took 2.9 hours; the learning-rate sweep for the four memory models took 1.2 hours.

\appendices\vspace{-3pt}

\section{Hyperparameters}
\begin{center}
\begin{minipage}{\columnwidth}
\centering\scriptsize
\captionof{table}{Training and evaluation settings.}\label{tab:hyper}
\setlength{\tabcolsep}{3pt}\renewcommand{\arraystretch}{0.9}
\begin{tabular}{lp{0.74\linewidth}}
\toprule
Component & Setting \\
\midrule
VAE & 3 epochs, batch 128, lr $10^{-4}$, $\beta=1$, every 2nd frame, seed 42 \\
LSTM-MDN & 256 units, 5 components, $D=12$, windows of 64, lr $10^{-3}$, batch 64, early stopping (patience 8, cap 150) \\
Other memories & batch 256, lr $3\times10^{-3}$ (from $\{3\times10^{-4},10^{-3},3\times10^{-3}\}$ by 10-epoch val.\ NLL), early stopping (patience 8, cap 100) \\
Termination loss & positive-class weight capped at 100 \\
CMA-ES & population 64, 8 rollouts/candidate, $\sigma_0=0.5$, 200 generations, selection on 128$\times$2 fixed starts \\
Dream & 200 steps, 10 context steps, no early termination \\
Real evaluation & 60 warm-up steps, steps 60--259 scored, env seeds 10000--10019 \\
\bottomrule
\end{tabular}
\end{minipage}
\end{center}

\section{Per-run controller results}
\begin{center}
\begin{minipage}{\columnwidth}
\centering\scriptsize
\captionof{table}{Unpenalized controllers: virtual score (128$\times$2 starts) and real score (20 paired seeds) for each CMA seed.}\label{tab:perrun}
\begin{tabular}{lcccccc}
\toprule
 & \multicolumn{2}{c}{seed 0} & \multicolumn{2}{c}{seed 1} & \multicolumn{2}{c}{seed 2} \\
$\tau$ & virtual & real & virtual & real & virtual & real \\
\midrule
0.1 & 92.6 & 153.8 & 106.5 & 144.5 & 106.4 & 100.1 \\
0.5 & 101.8 & 170.5 & 108.2 & 122.8 & 115.1 & 114.3 \\
1.0 & 99.4 & 128.1 & 90.6 & 3.6 & 91.7 & 129.8 \\
1.2 & 83.4 & 118.1 & 106.1 & 190.7 & 87.0 & 141.7 \\
\bottomrule
\end{tabular}
\end{minipage}
\end{center}

\section{Solver effort of the Neural CDE}
\begin{center}
\begin{minipage}{\columnwidth}
\centering\scriptsize
\captionof{table}{Adaptive-solver evaluations per unit step on 200 on-road validation windows (41{,}800 transitions). Spearman $\rho$: correlations of NFE with tile events, sharp steering, $|\Delta z|$ and $|\Delta a|$, in this order; $>$min: share of transitions above the minimum NFE; $R^2$ of a standardized regression on all four, with the 95th percentile of a time-shuffled null in parentheses.}\label{tab:nfe}
\setlength{\tabcolsep}{2.5pt}
\begin{tabular}{lcccc}
\toprule
rtol/atol & NFE mean $\pm$ std (range) & $>$min & Spearman $\rho$ & $R^2$ (null) \\
\midrule
$10^{-3}/10^{-4}$ & $15.00\pm0.00$ (15--15) & 0\% & undefined & 0 (0) \\
$10^{-5}/10^{-6}$ & $20.77\pm1.33$ (15--33) & 95.6\% & \begin{tabular}[c]{@{}c@{}}$+0.09,-0.37,$\\$+0.34,+0.28$\end{tabular} & 0.16 (0.07) \\
$10^{-6}/10^{-7}$ & $22.49\pm2.78$ (21--45) & 23.6\% & \begin{tabular}[c]{@{}c@{}}$-0.21,-0.24,$\\$+0.71,+0.37$\end{tabular} & 0.71 (0.44) \\
\bottomrule
\end{tabular}
\end{minipage}
\end{center}

\section*{Acknowledgment}
Parts of this work used AI assistance. The code pipeline was developed with AI coding agents, and a conversational AI assistant (Claude, Anthropic) helped with literature search, analysis scripts and drafting and editing of this text. The author ran the experiments, checked the reported numbers against the saved result files, and takes responsibility for the contents.

\bibliographystyle{IEEEtran}
\bibliography{refs}

\end{document}